\documentclass[lettersize,journal]{IEEEtran}
\usepackage{amsmath,amsfonts, amssymb}
\usepackage{algorithmic}
\usepackage{algorithm}
\usepackage{array}
\usepackage[caption=false,font=normalsize,labelfont=sf,textfont=sf]{subfig}
\usepackage{textcomp}
\usepackage{stfloats}
\usepackage{url}
\usepackage{verbatim}
\usepackage{graphicx}
\usepackage{cite}
\usepackage{kotex}
\usepackage{xcolor}
\usepackage{multirow}
\usepackage{comment}
\usepackage{hyperref}
\usepackage{algorithm}
\usepackage{algorithmic}
\usepackage{amsmath}
\usepackage{float}
\usepackage{enumitem}
\usepackage{multirow}

\begin{document}

\title{MonoEndoPos: Monocular Metric Position Estimation for Tendon-Driven Endoscopic Robots Using Vision–Hysteresis Fusion}

\author{Dong-Geol Lee, Hae Yeon Park, Dong-Soo Kwon, Jee-Hwan Ryu, and Hansoul Kim
}

\markboth{Journal of \LaTeX\ Class Files,~Vol.~14, No.~8, August~2021}%
{Shell \MakeLowercase{\textit{et al.}}: A Sample Article Using IEEEtran.cls for IEEE Journals}

\maketitle

\begin{abstract}
Flexible endoscopic robots offer considerable potential for automating minimally invasive surgical procedures within the gastrointestinal tract. However, accurate 3D end-effector position estimation remains challenging owing to the difficulty of integrating joint-level sensors into miniaturized robotic structures, the hysteretic behavior of tendon-driven mechanisms, and scale inaccuracies in monocular depth estimation. This study presents \textbf{MonoEndoPos}, a monocular metric-scale position estimation framework that integrates visual observations with hysteresis-aware kinematic predictions. The proposed framework leverages two pretrained foundation models, UniDepthV2 and Segment Anything Model 2, for monocular depth estimation and robot segmentation, respectively. By exploiting the known geometry of the endoscopic robot as a metric reference, the proposed calibration method compensates for scale inaccuracies in monocular depth estimation without requiring stereo-based initialization or additional sensing hardware. Furthermore, the hysteretic behavior of each bending degree of freedom is characterized using the Bouc--Wen model and incorporated into forward kinematics to predict the 3D end-effector position. The resulting kinematic predictions and metrically calibrated visual observations are integrated through a Kalman filter. Experimental evaluations using a four-degree-of-freedom tendon-driven endoscopic robot demonstrated that \textbf{MonoEndoPos} achieved an average 3D root mean square error of 2.76~mm across two experimental trajectories, reducing the estimation error by 9.0--11.9\% and 25.6--33.6\% compared with the standalone vision-based and model-based estimators, respectively. These results demonstrate the feasibility of the proposed framework as a foundation for position feedback in autonomous robotic endoscopic surgery.
\end{abstract}

\def\abstractname{Note to Practitioners}
\begin{abstract}
Accurate estimation of the end-effector position is essential for advancing robotic endoscopic surgery beyond conventional teleoperation. However, the limited space available in flexible endoscopic robots makes it difficult to incorporate additional position sensors, while friction and hysteresis in tendon-driven mechanisms introduce uncertainties in conventional kinematic predictions. This study proposes a position estimation framework that utilizes images acquired from a single endoscopic camera together with robot actuation information. A practical advantage of the proposed approach is that the known geometry of the robot itself serves as a reference for recovering metric-scale information, eliminating the need for additional sensing hardware or stereo cameras. Furthermore, the use of pretrained foundation models reduces the need to collect robot-specific training datasets and facilitates adaptation to different robotic instrument designs. Experimental results indicate that combining visual observations with kinematic predictions improves position estimation accuracy compared with using either approach independently. Although the proposed framework was validated using a 3D-printed prototype in a dry-lab environment, further improvements in estimation accuracy and computational latency, together with validation under clinically representative conditions involving blood, surgical smoke, and tissue occlusion, are necessary before its application to autonomous endoscopic procedures.
\end{abstract}


\section{Introduction}\label{sec:introduction}
\IEEEPARstart{S}{urgical} robots have revolutionized minimally invasive surgery by enabling enhanced dexterity, precision, and stability during complex surgical procedures. In particular, the da Vinci surgical system developed by Intuitive Surgical has demonstrated remarkable clinical impact, performing more than 3.1 million procedures worldwide in 2025 \cite{intuitive2026results}. Recently, flexible endoscopic robots have emerged as a promising next-generation surgical robotic platform \cite{chiu2021colonic, berthet20182, nageotte2020stras, hwang2020k, kim2023endoscopic}. Unlike conventional rigid-type robotic systems such as the da Vinci platform, flexible endoscopic robots employ tendon-driven mechanisms (TDM) that allow surgical instruments to navigate through highly constrained anatomical pathways, such as the gastrointestinal (GI) tract, and access deep and narrow surgical sites that are difficult to reach using rigid instruments.

Despite the growing interest in flexible endoscopic robots, research on surgical task automation has predominantly focused on conventional rigid-link surgical robotic platforms, such as the da Vinci Research Kit (dVRK). With the rapid advancement of artificial intelligence and foundation models, these platforms have enabled significant progress beyond conventional teleoperation toward autonomous execution of a wide range of surgical tasks. For example, autonomous peg transfer, a representative benchmark for evaluating robotic manipulation and coordination in minimally invasive surgery, has achieved remarkable performance~\cite{hwang2022automating, hwang2020superhuman}. Furthermore, encouraging results have been reported for autonomous tissue debridement involving the removal of necrotic tissue~\cite{seita2018fast, murali2015learning}, shunt insertion procedures requiring precise tool navigation and positioning~\cite{dharmarajan2023automating, dharmarajan2023trimodal, dharmarajan2023robot}, and complex suturing tasks that demand accurate needle handling and bimanual coordination~\cite{hari2024stitch, hari2025stitch} in controlled experimental settings.

Extending these advances in surgical task automation to flexible endoscopic robots remains a significant challenge owing to their fundamentally different mechanical and actuation characteristics. Accurate and reliable estimation of the metric-scale state of the end-effector is a fundamental prerequisite for autonomous robotic manipulation, as it provides essential information for motion planning, feedback control, and precise interaction with surrounding tissues. In conventional rigid-link surgical robots, the end-effector pose can be reliably estimated using joint encoder measurements and well-established kinematic models. In contrast, achieving accurate and reliable metric-scale state estimation in tendon-driven flexible endoscopic robots is considerably more challenging due to the following key limitations:
\begin{itemize}
    \item \textbf{Constraints on Additional Sensor Integration:} Flexible endoscopic robots are designed to operate within highly constrained anatomical environments, such as the GI tract, imposing strict requirements on the overall robot diameter. These dimensional constraints make it difficult to integrate additional sensors, particularly joint encoders commonly employed in conventional rigid-link robotic systems, for direct measurement of the robot states. Consequently, the monocular endoscopic camera inherently available in commercial endoscopes typically serves as the primary sensing modality for state estimation \cite{chiu2021colonic, berthet20182, nageotte2020stras, hwang2020k, kim2023endoscopic}.

    \item \textbf{Limitations of Model-Based State Estimation:} Flexible endoscopic robots commonly employ TDMs to achieve the flexibility required for navigating tortuous anatomical pathways. However, TDMs inherently exhibit hysteresis arising from nonlinear friction, tendon elongation, and tendon slack \cite{do2014hysteresis, miyasaka2016hysteresis, do2015nonlinear, liang2017novel, kim2020effect}. Although hysteresis modeling can improve the accuracy of model-based state estimation by accounting for such nonlinear transmission characteristics, the hysteresis behavior is highly dependent on the robot configuration and operating conditions within the GI tract. Consequently, relying solely on hysteresis-based models may be insufficient to achieve accurate and reliable metric-scale state estimation across varying operating conditions.
\end{itemize}

To address these challenges, various vision-based methods have been proposed to estimate the states of continuum robots without requiring embedded sensors. Early studies utilized RGB-D sensing together with fiducial markers attached to the robot to estimate the physical configuration of continuum manipulators and model their hysteresis behavior~\cite{park2024hysteresis}. Subsequently, RGB-D sensing and fiducial markers were further employed for real-time configuration estimation of extensible continuum manipulators~\cite{park2024sam}. More recently, a markerless stereo vision framework was introduced to directly estimate the 6D pose of continuum manipulators using dual endoscopic cameras without requiring fiducial markers or embedded sensors~\cite{park2026markerless}. However, as discussed earlier, the practical deployment of RGB-D sensing and stereo vision systems in clinical environments remains limited for compact continuum robots operating within highly constrained anatomical spaces. To overcome these limitations, recent studies have increasingly focused on estimating the pose of continuum robots using only a monocular endoscopic camera. Wang \textit{et al.} proposed a framework that combines an automatic color-based labeling strategy---built upon the CIE Lab color space together with Otsu thresholding and Gabor filtering---with random-forest segmentation and level-set-based region alignment optimization for 6D pose estimation~\cite{wang2023vision}. Subsequently, Zhou \textit{et al.} addressed the same problem by combining STPPE-Net, trained on domain-randomized synthetic data, with a region-based optimization module~\cite{zhou2024markerless}. More recently, Lee \textit{et al.} proposed a monocular vision-based framework that combines foundation models for segmentation and depth estimation with geometric modeling of continuum robots to estimate robot bending angles~\cite{lee2026monoendocal}. However, some existing approaches require stereo-based initialization to recover metric-scale information due to the inherent scale ambiguity of monocular vision~\cite{wang2023vision, lee2026monoendocal}, while robust operation under practical disturbances remains challenging~\cite{zhou2024markerless}. Therefore, there is a need for a simple and efficient framework capable of accurately estimating the metric-scale state of continuum robots without requiring additional sensing modalities beyond a monocular endoscopic camera.


\begin{figure}[t]
   \centering
   \includegraphics[width=0.50\textwidth]{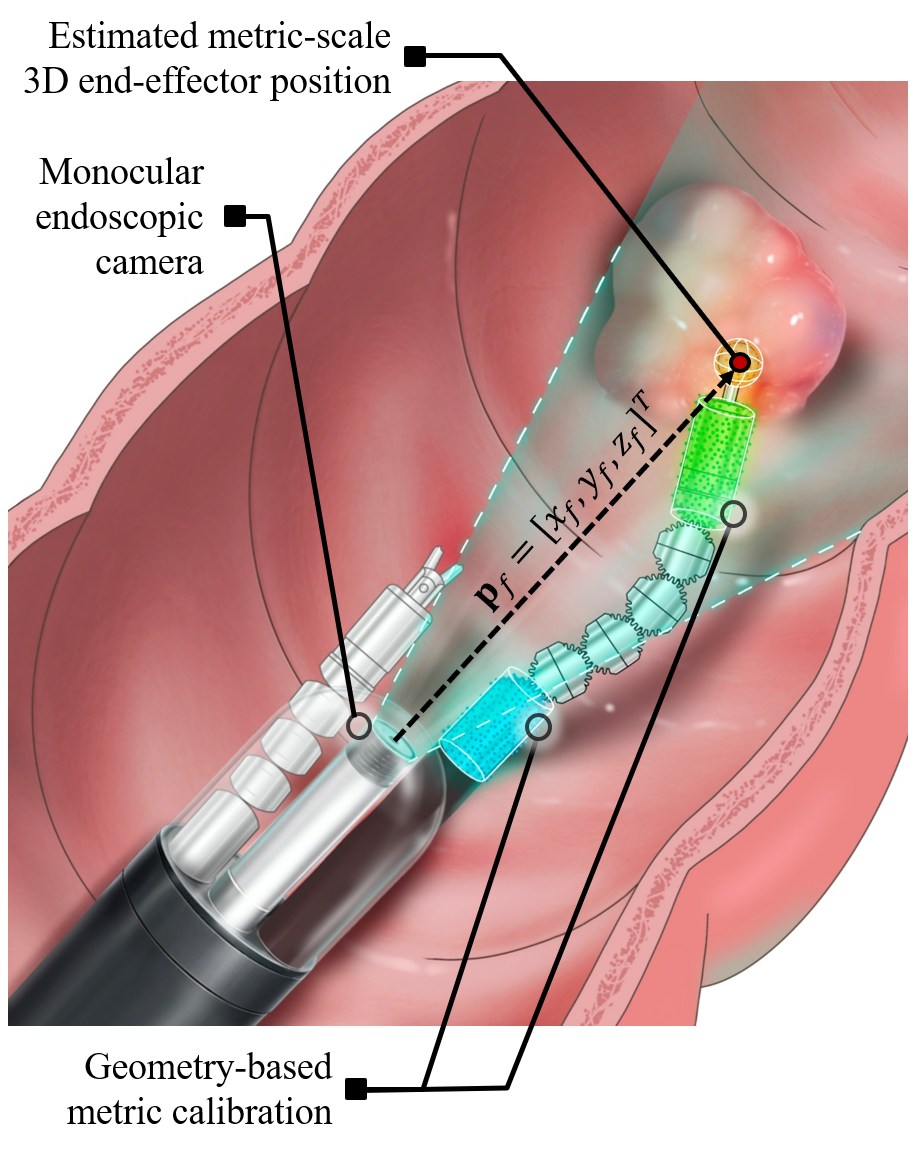} 
\vspace*{-3mm}    \caption{Conceptual illustration of the proposed \textbf{MonoEndoPos} framework for monocular metric-scale 3D end-effector position estimation of tendon-driven endoscopic robots. The known geometric characteristics of the robot joints are exploited to metrically calibrate the segmented monocular point clouds. The resulting vision-based position observations are integrated with hysteresis-based kinematic predictions through a Kalman filter to estimate the metric-scale 3D position of the end-effector in the camera coordinate system.}
   \label{fig:1_overview}
\end{figure}

In this study, we propose \textbf{MonoEndoPos}, a monocular metric-scale position estimation framework that integrates metrically calibrated visual observations with hysteresis-aware kinematic predictions to accurately estimate the 3D position of the robot end-effector in GI environments. As illustrated in Fig.~\ref{fig:1_overview}, the robotic system is first navigated through the curved GI tract toward the target lesion. Once the target site is reached, \textbf{MonoEndoPos} is activated prior to surgical task execution to continuously estimate the end-effector position. A key idea of the proposed framework is to exploit the known geometry of the endoscopic robot itself as a metric reference to compensate for scale inaccuracies in monocular depth estimation. In the vision-based approach, two foundation models, UniDepthV2~\cite{piccinelli2025unidepthv2} and Segment Anything Model 2 (SAM2)~\cite{ravi2025sam}, are employed for monocular depth estimation and segmentation, respectively. The resulting depth maps and segmentation masks are combined to reconstruct point clouds of selected continuum joints and the end-effector. By exploiting the known geometric parameters of the selected joints and their corresponding segmented point clouds, metric-scale calibration is performed to obtain metrically accurate point clouds, from which the 3D end-effector position is estimated. In the model-based approach, following the monocular vision-based hysteresis modeling method proposed by Lee \textit{et al.}~\cite{lee2026monoendocal}, the hysteretic behavior of each bending degree of freedom (DOF) is independently modeled using the Bouc--Wen model. The estimated bending angles are subsequently incorporated into the robot's forward kinematics to predict the 3D end-effector position. While vision-based observations provide direct measurements of the end-effector position, they are susceptible to uncertainties in monocular depth estimation and segmentation. Conversely, model-based predictions enable continuous position estimation independently of visual observations but remain sensitive to modeling inaccuracies. To exploit these complementary characteristics, the proposed framework integrates vision-based position observations with hysteresis-aware kinematic predictions through a Kalman filter to enhance the accuracy and robustness of metric-scale 3D end-effector position estimation.

\begin{figure*}[t]
    \centering
    \includegraphics[width=1.0\textwidth]{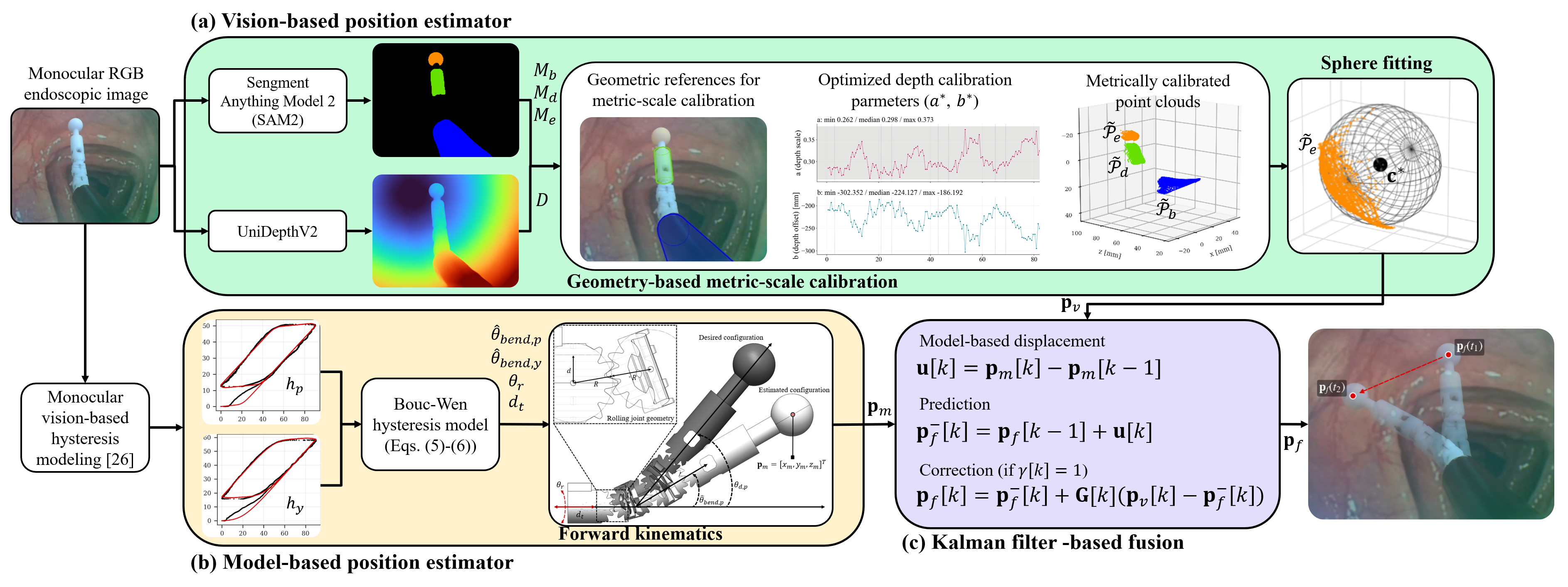}
    \caption{Overview of the proposed \textbf{MonoEndoPos} framework. (a) Vision-based position estimator incorporating monocular depth estimation, robot segmentation, geometry-based metric-scale calibration, and sphere fitting. (b) Model-based position estimator combining Bouc--Wen hysteresis modeling with forward kinematics. (c) Kalman filter-based fusion incorporating model-based displacements for prediction and vision-based position observations for correction to achieve accurate metric-scale 3D end-effector position estimation.}
    \label{fig:2_framework}
\end{figure*}

Three main contributions of this study can be summarized as follows:
\begin{itemize}
    \item We introduce \textbf{MonoEndoPos}, a novel monocular framework for metric-scale 3D end-effector position estimation in tendon-driven endoscopic robots. The proposed framework integrates metrically calibrated visual observations with hysteresis-aware kinematic predictions through a Kalman filter to exploit the complementary characteristics of both approaches.
    \item We propose a geometry-based metric-scale calibration method that exploits the known geometry of the robot itself as a metric reference. By leveraging the known geometric parameters of selected continuum joints and their corresponding segmented point clouds, the proposed method compensates for scale inaccuracies in monocular depth estimation without requiring stereo-based initialization or additional sensing hardware.
    \item By leveraging the generalization and zero-shot capabilities of foundation models, the proposed framework reduces reliance on robot-specific training data, facilitating its adaptation to diverse tendon-driven endoscopic robot designs without requiring robot-specific retraining of the employed foundation models.
\end{itemize}

The remainder of this paper is structured as follows: Section~\ref{sec:method} describes the proposed framework, \textbf{MonoEndoPos}, covering vision-based position estimation with geometry-based metric-scale calibration, hysteresis-based kinematic position estimation, and Kalman filter-based fusion. Section~\ref{sec:experiment} describes the experimental setup and evaluation protocols, and Section~\ref{sec:results} presents the experimental results validating the accuracy of \textbf{MonoEndoPos}. Finally, Sections~\ref{sec:discussion} and~\ref{sec:conclusion} discuss the findings and limitations of the proposed framework, summarize the key conclusions, and outline directions for future research.

\section{Development of the MonoEndoPos Metric-Scale Position Estimation Framework} \label{sec:method}
Fig.~\ref{fig:2_framework} illustrates the proposed \textbf{MonoEndoPos} framework for monocular metric-scale 3D position estimation of tendon-driven endoscopic robots. The framework comprises three main components:

\begin{itemize}
    \item First, vision-based position estimation is performed by employing UniDepthV2 and SAM2 to generate segmented monocular point clouds of selected continuum joints and the end-effector. The generated point clouds are metrically calibrated by exploiting the known geometric parameters of the selected joints, enabling metric-scale 3D position estimation of the end-effector.
    \item In parallel, model-based position estimation is performed by integrating independently identified nonlinear hysteresis models of the pitch and yaw bending DOFs with the robot's forward kinematics to predict the metric-scale 3D position of the end-effector.
    \item Finally, the vision-based position observations and hysteresis-based kinematic predictions are integrated through a Kalman filter, leveraging their complementary characteristics to enhance the accuracy of metric-scale 3D position estimation.
\end{itemize}
The following subsections describe the methodological formulation and implementation of each component of \textbf{MonoEndoPos}.

\subsection{Vision-Based Metric-Scale Position Estimation}\label{sec:vision_based_estimator}
The vision-based position estimator operates in three sequential steps: (1) generating segmented 3D point clouds of selected continuum joints and the end-effector from monocular endoscopic images, (2) calibrating the metric scale of the reconstructed point clouds by exploiting the known geometric parameters of the selected joints, and (3) estimating the 3D position of the end-effector through geometric modeling of its calibrated point cloud. The overall estimation procedure is detailed in Algorithm~\ref{alg:vision_based_estimation}, and each step is described in the following subsections.

\begin{algorithm}[t]
\caption{Vision-based metric-scale end-effector position estimation.}
\label{alg:vision_based_estimation}
\begin{algorithmic}[1]
\STATE \textbf{Input:} RGB image $I$, camera intrinsics $\mathbf{K}$, prompts $\Pi$, known radii $(R_b,R_d,R_e)$, inlier tolerance $\epsilon$
\vspace{1.5mm}
\STATE \textbf{Step 1: Point Cloud Generation and Segmentation}
\STATE Estimate depth map: $D=\text{UniDepthV2}(I,K)$
\STATE Generate masks: $(M_b,M_d,M_e)=\text{SAM2}(I,\Pi)$
\FOR{$j\in\{b,d,e\}$}
    \STATE $\mathcal{P}_j=\text{BackProject}(D\odot M_j,\mathbf{K})$
\ENDFOR

\vspace{1.5mm}

\STATE \textbf{Step 2: Metric-Scale Calibration}
\STATE Define affine calibration:
$\tilde{\mathbf{q}}_i(a,b)=\left(a+\frac{b}{z_i}\right)\mathbf{q}_i$
\STATE Fit cylinders to the silhouettes of $M_b$ and $M_d$ with known radii $R_b$ and $R_d$
\STATE Compute cylinder depths $z_i^{\mathrm{cyl}}$ for $\mathbf{q}_i\in\mathcal{P}_b\cup\mathcal{P}_d$
\STATE Optimize calibration parameters:
\STATE $\displaystyle (a^*,b^*)=\underset{a,b}{\operatorname{argmin}}
\sum_{j\in\{b,d\}}\frac{1}{N_j}\sum_{\mathbf{q}_i\in\mathcal{P}_j}\rho\!\left(az_i+b-z_i^{\mathrm{cyl}}\right)$
\STATE Calibrate the end-effector point cloud:
\STATE $\displaystyle \tilde{\mathcal{P}}_e=
\left\{\left(a^*+\frac{b^*}{z_i}\right)\mathbf{q}_i
\mid \mathbf{q}_i\in\mathcal{P}_e\right\}$

\vspace{1.5mm}
\STATE \textbf{Step 3: End-Effector Position Estimation}
\STATE Identify inliers using fixed-radius RANSAC:
$(\mathbf{c}_0,\mathcal{I})=\text{RANSAC}(\tilde{\mathcal{P}}_e,R_e,\epsilon)$
\STATE Optimize the sphere center starting from $\mathbf{c}_0$:
\STATE $\displaystyle \mathbf{c}^*=
\underset{\mathbf{c}\in\mathbb{R}^3}{\operatorname{argmin}}
\sum_{i\in\mathcal{I}}
(\|\tilde{\mathbf{q}}_i-\mathbf{c}\|_2-R_e)^2$
\STATE \textbf{Return:} $\mathbf{p}_v=\mathbf{c}^*=[x_v,y_v,z_v]^T$
\end{algorithmic}
\end{algorithm}

\subsubsection{Monocular Point Cloud Generation and Segmentation}\label{sec:pcd_generation}
To estimate the end-effector position of the endoscopic robot in 3D space, it is essential to reconstruct accurate 3D point clouds from monocular endoscopic images. In the proposed framework, point clouds of selected continuum joints and the end-effector serve two distinct purposes. The former are used to calibrate the metric scale of the reconstructed point clouds by exploiting the known geometric parameters of the robot, whereas the latter is used to estimate the 3D position of the end-effector after metric-scale calibration. Therefore, accurate depth estimation and precise segmentation of these targeted robot components are essential for reliable metric-scale position estimation.

A 4~mm diameter endoscopic camera (FKD-V20904LH-76-01, MISUMI Electronics Corp.) was employed to acquire RGB images at a resolution of $1280 \times 720$ pixels. Considering the challenges associated with acquiring ground-truth depth data in surgical environments, we employ UniDepthV2, a foundation model designed to infer dense metric depth maps directly from single RGB images. Its strong generalization capabilities enable depth estimation without requiring environment-specific training or fine-tuning. Nevertheless, endoscopic environments are characterized by highly constrained workspaces and millimeter-scale robotic motions, where even small inaccuracies in monocular depth estimation can lead to substantial errors relative to the scale of robot motion. Consequently, direct application of pretrained metric depth estimation models may not provide sufficient accuracy for precise robotic position estimation, necessitating further metric-scale calibration. To extract the point clouds of selected continuum joints and the end-effector, these components must be individually segmented from the surrounding scene. For this purpose, we employ SAM2, a foundation model that enables selective segmentation of target components through simple user-defined prompts. Its zero-shot segmentation capabilities facilitate adaptation to diverse endoscopic robot geometries without requiring robot-specific training.

\begin{figure}[t]
   \centering
   \includegraphics[width=0.50\textwidth]{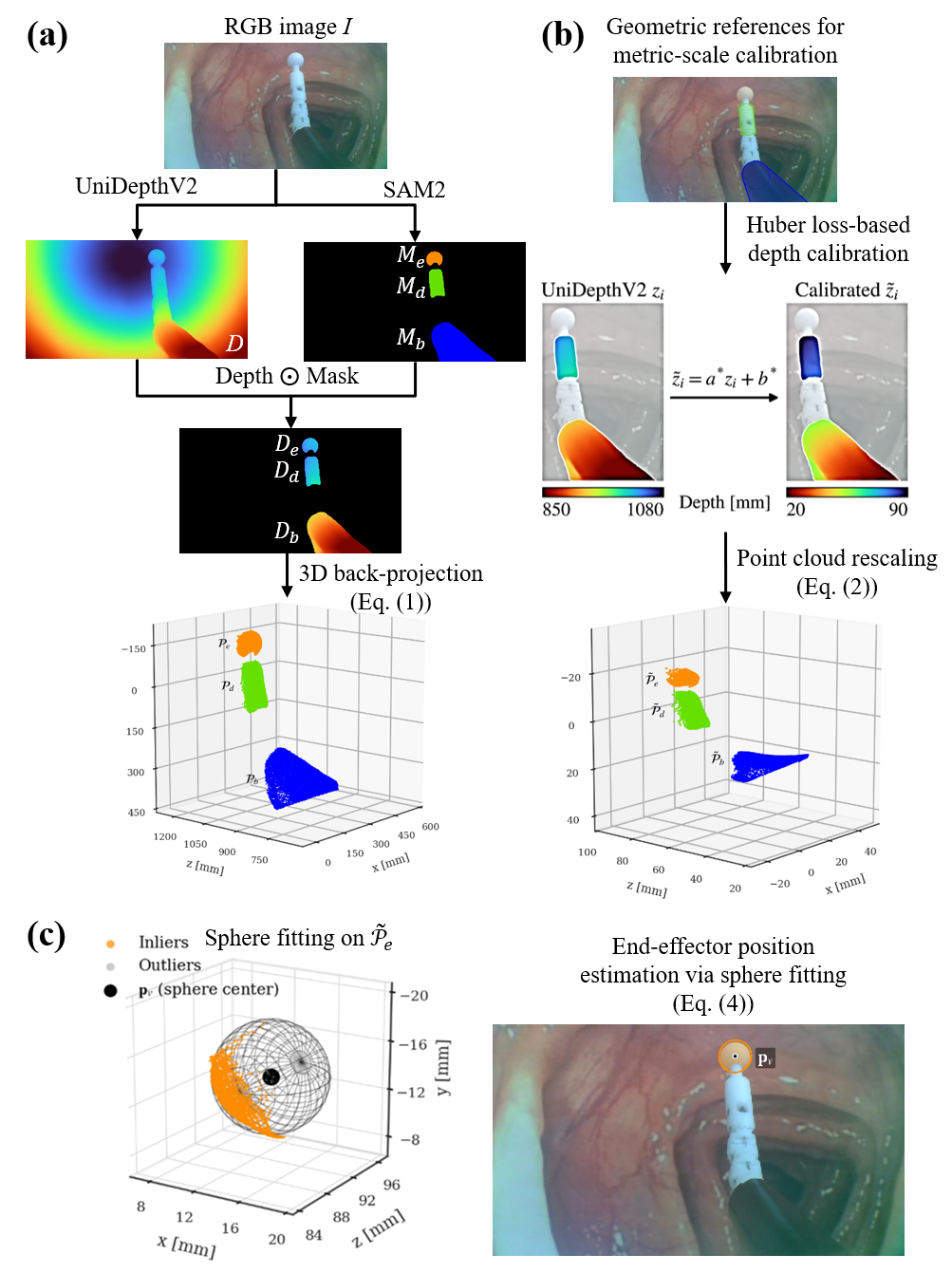} 
\vspace*{-3mm}    \caption{Vision-based metric-scale position estimation in \textbf{MonoEndoPos}. (a) Generation of segmented monocular point clouds through depth estimation using UniDepthV2, segmentation using SAM2, and 3D back-projection. (b) Geometry-based metric-scale calibration exploiting the known cylindrical geometries of the base and distal joints through Huber loss-based depth calibration and point cloud rescaling. (c) 3D end-effector position estimation via fixed-radius sphere fitting to the metrically calibrated end-effector point cloud.}
   \label{fig:3}
\end{figure}

Let $j\in\{b,d,e\}$ denote the base joint, distal joint, and end-effector, respectively. Given the estimated depth map $D$ and the segmentation mask $M_j$, each masked pixel $(u_i,v_i)\in M_j$ is back-projected into the camera coordinate system as:

\begin{equation}
    \mathbf{q}_i=[x_i,y_i,z_i]^T=D(u_i,v_i)\,\mathbf{K}^{-1}[u_i,\,v_i,\,1]^T,
    \label{eq:backprojection}
\end{equation}
where $z_i=D(u_i,v_i)$ denotes the estimated depth of the pixel, yielding the segmented point cloud $\mathcal{P}_j=\{\mathbf{q}_i \mid (u_i,v_i)\in M_j\}$. The process of generating the segmented point cloud of a selected joint from a single RGB image is illustrated in Fig.~\ref{fig:3}(a).

\subsubsection{Geometry-Based Metric-Scale Calibration}\label{sec:metric-scale}
In this study, the base and distal joints of the endoscopic robot are selected as geometric references for metric-scale calibration. Both components exhibit cylindrical geometries with known physical radii, denoted by $R_b$ and $R_d$, respectively. These geometric parameters are exploited to compensate for residual scale and offset inaccuracies in the reconstructed monocular point clouds. The overall procedure for geometry-based metric-scale calibration is illustrated in Fig.~\ref{fig:3}(b).


Let $\mathcal{P}_b$ and $\mathcal{P}_d$ denote the segmented point clouds of the base and distal joints obtained by \eqref{eq:backprojection}, respectively. To correct inaccuracies in monocular metric depth estimation, we employ an affine depth calibration model, $\tilde{z}_i=az_i+b$, where $a$ and $b$ denote the scale factor and depth offset, respectively. Based on the perspective projection model, the calibrated 3D point is expressed as:

\begin{equation}
    \tilde{\mathbf{q}}_i
    = \frac{\tilde{z}_i}{z_i}\mathbf{q}_i
    = \left(a+\frac{b}{z_i}\right)\mathbf{q}_i.
    \label{eq:affine_pcd_calibration}
\end{equation}
This formulation preserves the direction of each camera projection ray while correcting the depth and corresponding 3D coordinates.

To determine the optimal calibration parameters, we exploit the known cylindrical geometries of both the base and distal joints. For each joint, a cylinder with the known radius is fitted to the silhouette of its segmentation mask. Since the two silhouette boundaries of a cylinder with a known radius constrain its axis in the camera coordinate system, the fitted cylinder is obtained in metric scale without relying on the estimated depth. Let $z_i^{\mathrm{cyl}}$ denote the depth at which the camera ray of the $i$-th point intersects the front surface of the fitted cylinder; points whose rays do not intersect the cylinder are excluded. The optimal affine calibration parameters are determined by minimizing the discrepancies between the calibrated depths and their corresponding cylinder depths through the following robust least-squares optimization:

\begin{equation}
    (a^{*},b^{*})=
    \underset{a,b}{\operatorname{argmin}}
    \sum_{j\in\{b,d\}}\frac{1}{N_j}
    \sum_{\mathbf{q}_i\in\mathcal{P}_j}
    \rho\!\left(az_i+b-z_i^{\mathrm{cyl}}\right),
    \label{eq:metric_scale_optimization}
\end{equation}
where $\rho(\cdot)$ denotes the Huber loss for suppressing outliers, and $N_j$ is the number of points in $\mathcal{P}_j$, which balances the contributions of the two joints.
By simultaneously enforcing geometric consistency across the two joints located at different depths, the scale factor and depth offset can be jointly estimated.
Furthermore, $(a,b)$ are re-estimated at every frame, thereby compensating for frame-to-frame scale fluctuations of the monocular depth estimates.
Finally, the optimized calibration parameters $a^{*}$ and $b^{*}$ are applied to the reconstructed point clouds according to \eqref{eq:affine_pcd_calibration}, enabling metric-scale reconstruction of the end-effector point cloud without requiring additional sensing hardware.

\subsubsection{Geometry-Based End-Effector Position Estimation}
To validate the effectiveness of the proposed framework, an endoscopic robot equipped with a ball-shaped tip was adopted in this study for two main reasons. First, ball-tipped endoscopic instruments are commonly used in endoscopic submucosal dissection (ESD) for the resection of GI lesions, making them clinically relevant to the intended application of the proposed framework. Second, the simple and well-defined spherical geometry of the end-effector allows geometric modeling uncertainties to be minimized, facilitating an independent evaluation of the proposed position estimation framework without introducing additional errors associated with complex end-effector geometries.

Based on the procedures described in Sections~\ref{sec:pcd_generation} and~\ref{sec:metric-scale}, a metrically calibrated point cloud of the end-effector is obtained. Similar to the base and distal joints, the geometric parameters of the end-effector are known a priori. Given its spherical geometry, the 3D position of the end-effector can be determined by estimating the center of a sphere with a known physical radius.

Let $\tilde{\mathcal{P}}_e=\{\tilde{\mathbf{q}}_i\}_{i=1}^{N}$ denote the metrically calibrated point cloud of the end-effector, and $R_e$ denote its known physical radius. To mitigate the influence of outliers arising from depth estimation and segmentation inaccuracies, we employ a random sample consensus (RANSAC)-based sphere fitting approach with a fixed-radius constraint. The sphere center is subsequently refined through nonlinear least-squares optimization by minimizing the geometric discrepancies between the identified inliers and the spherical surface:

\begin{equation}
    \mathbf{c}^{*} =
    \underset{\mathbf{c}\in\mathbb{R}^{3}}{\operatorname{argmin}}
    \sum_{i\in\mathcal{I}}
    \left(
        \left\|\tilde{\mathbf{q}}_i-\mathbf{c}\right\|_2-R_e
    \right)^2,
    \label{eq:sphere_fitting}
\end{equation} 
where $\mathcal{I}$ denotes the set of inliers identified through RANSAC, i.e., the points whose distances to the spherical surface are within the tolerance $\epsilon$. Since the sphere radius $R_e$ is fixed, only the three coordinates of the sphere center are optimized. Finally, the vision-based metric-scale 3D position of the end-effector in the camera coordinate system is defined as $\mathbf{p}_v=\mathbf{c}^{*}=[x_v,y_v,z_v]^T$, where $\mathbf{c}^{*}$ is the center of the optimally fitted sphere. The resulting fitted sphere and its estimated center are illustrated in Fig.~\ref{fig:3}(c).




\subsection{Hysteresis-Based Kinematic Position Estimation}\label{sec:model_based_estimator}
\subsubsection{Hysteresis-Based Bending Angle Estimation}
\label{sec:hysteresis_modeling}
\begin{figure}[t]
   \centering
   \includegraphics[width=0.50\textwidth]{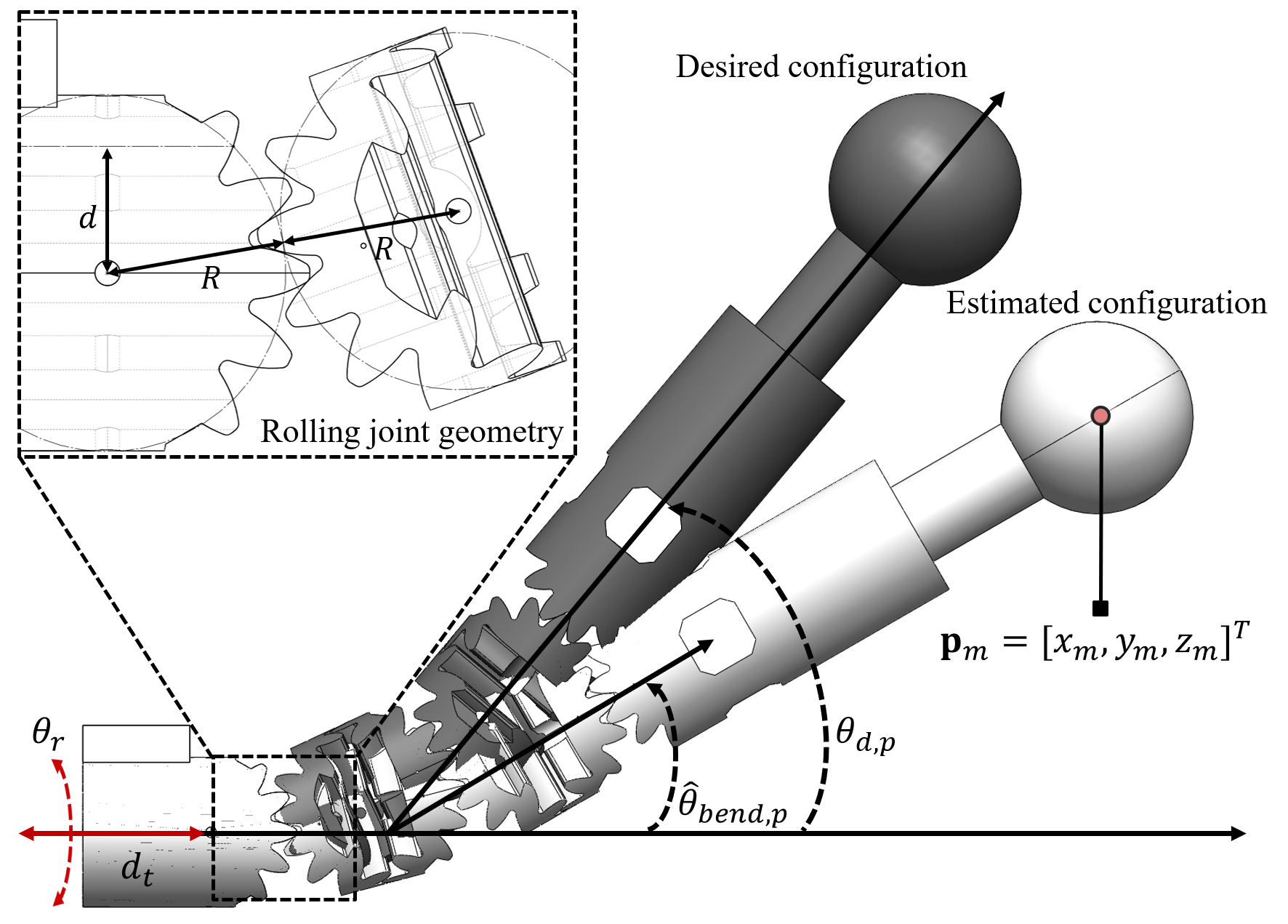} 
\vspace*{-3mm}    \caption{Structural schematic of the tendon-driven endoscopic robot used in this study, illustrating its four DOFs (pitch bending, yaw bending, rotation, and translation), the discrepancies between the desired and actual bending angles caused by tendon-induced hysteresis, and the model-based end-effector position obtained through forward kinematics.}
   \label{fig:4}
\end{figure}

As illustrated in Fig.~\ref{fig:4}, a typical tendon-driven endoscopic robot has four DOFs: pitch bending, yaw bending, rotation, and translation. Among these DOFs, pitch and yaw bending are driven by TDMs, whose inherent nonlinear hysteresis leads to discrepancies between the desired and actual bending angles. 

As demonstrated by Lee \textit{et al.}~\cite{lee2026monoendocal}, the hysteretic behavior of each bending DOF can be independently modeled by combining monocular vision with the Bouc--Wen model. Accordingly, this study adopts the same approach to characterize the hysteretic behavior of the pitch and yaw bending DOFs. Based on the identified model parameters, the actual bending angles corresponding to the desired bending angle inputs are estimated as follows:

\begin{equation}
    \hat{\theta}_{bend,j}
    = \alpha_j \theta_{d,j} + \beta_j h_j,
    \label{eq:hysteresis_angle}
\end{equation}
\begin{equation}
    \begin{aligned}
        \dot{h}_j ={}&
        A_j \dot{\theta}_{d,j}
        - B_j \left|\dot{\theta}_{d,j}\right|
        \left|h_j\right|^{\gamma_j-1}h_j \\
        &- C_j \dot{\theta}_{d,j}
        \left|h_j\right|^{\gamma_j},
    \end{aligned}
    \label{eq:hysteresis_dynamics}
\end{equation}
where $j \in \{p,y\}$ denotes the pitch and yaw bending DOFs, respectively, $\theta_{d,j}$ is the desired bending angle, $\hat{\theta}_{bend,j}$ is the estimated actual bending angle, and $h_j$ is the hysteretic internal variable capturing the memory effect of the TDM. The model parameters $\alpha_j$, $\beta_j$, $A_j$, $B_j$, $C_j$, and $\gamma_j$ are independently identified for each bending DOF using the L-BFGS-B optimization algorithm by minimizing the discrepancies between the modeled and experimentally obtained bending angles. Unlike the bending DOFs, the rotation and translation DOFs are directly actuated and are therefore assumed to exhibit negligible hysteresis in this study. The rotation angle and translational displacement are denoted by $\theta_r$ and $d_t$, respectively.

\subsubsection{End-Effector Position Calculation via Forward Kinematics}
\label{sec:forward_kinematics}
By incorporating the hysteresis-based bending angle estimates together with the rotation angle and translational displacement defined in the preceding subsection, the metric-scale 3D position of the end-effector can be calculated through forward kinematics. As illustrated in Figs.~\ref{fig:4} and \ref{fig:5}, the kinematic formulation additionally incorporates the known geometric parameters of the endoscopic robot, including the rolling joint parameters $R$, $B$, and $d$, the joint lengths $l_1$, $l_2$, and $l_3$, and the distance from the last joint to the center of the end-effector, $d_{tip}$. The specific values of these geometric parameters are determined based on the prototype design described in Section~\ref{sec:prototype_setup}. Accordingly, the model-based end-effector position is expressed as follows:
\begin{equation}
    \begin{aligned}
        \mathbf{p}_m
        &= [x_m,y_m,z_m]^T \\
        &= f_{\mathrm{FK}}\big(
        \hat{\theta}_{bend,p},
        \hat{\theta}_{bend,y},
        \theta_r,d_t; \\
        &\qquad\qquad
        R,B,d,l_1,l_2,l_3,d_{tip}
        \big),
    \end{aligned}
    \label{eq:model_based_position}
\end{equation}
where $f_{\mathrm{FK}}(\cdot)$ denotes the forward kinematic mapping formulated using the modified Denavit--Hartenberg convention, including the coordinate transformation from the robot base to the camera coordinate system. Thus, $\mathbf{p}_m$ represents the model-based metric-scale 3D position of the robot end-effector expressed in the camera coordinate system, ensuring spatial consistency with the vision-based position estimate $\mathbf{p}_v$.


\color{black} 
\subsection{Kalman Filter-Based Vision--Hysteresis Fusion}\label{sec:kalman_fusion}
The vision-based and model-based position estimators described in Sections~\ref{sec:vision_based_estimator} and~\ref{sec:model_based_estimator} exhibit complementary error characteristics. The vision-based estimate $\mathbf{p}_v$ is an absolute observation of the end-effector position, but it fluctuates from frame to frame owing to depth estimation and segmentation inaccuracies, particularly along the optical axis, since the depth of a point is not directly constrained by its image coordinates. In contrast, the model-based estimate $\mathbf{p}_m$ is smooth and available regardless of the image quality, but it contains time-varying systematic errors arising from the mismatch between the identified hysteresis model and the actual behavior of the TDM. To exploit these complementary characteristics, the change of $\mathbf{p}_m$ between consecutive time steps is used to predict the end-effector position, and $\mathbf{p}_v$ is used to correct the predicted position.

\subsubsection{Process and Measurement Models}
Let $k$ denote the discrete time index of the filter, which is executed at the sampling period of the model-based estimator. Let $\mathbf{p}_m[k]$ denote the model-based estimate $\mathbf{p}_m$ in \eqref{eq:model_based_position} at time step $k$, and let $\mathbf{p}_v[k]$ denote the vision-based estimate $\mathbf{p}_v$ in Algorithm~\ref{alg:vision_based_estimation} obtained from an image captured at time step $k$. The model-based estimate only requires integrating \eqref{eq:hysteresis_dynamics} and evaluating \eqref{eq:model_based_position}, so that $\mathbf{p}_m[k]$ is available at every time step. In contrast, $\mathbf{p}_v[k]$ is available only at some of the time steps, because processing each image takes considerably longer than one time step of the filter and a valid observation is not always obtained from a processed image.

Furthermore, let $\mathbf{p}[k]\in\mathbb{R}^3$ denote the true, unknown end-effector position at time step $k$, which is the state to be estimated. The error of the model-based estimate is defined as $\mathbf{e}[k]=\mathbf{p}_m[k]-\mathbf{p}[k]$. Defining the model-based displacement between consecutive time steps as
\begin{equation}
    \mathbf{u}[k]=\mathbf{p}_m[k]-\mathbf{p}_m[k-1],
    \label{eq:model_displacement}
\end{equation}
and substituting $\mathbf{p}_m[k]=\mathbf{p}[k]+\mathbf{e}[k]$, the true position satisfies
\begin{equation}
    \begin{aligned}
        \mathbf{p}[k]&=\mathbf{p}[k-1]+\mathbf{u}[k]+\mathbf{w}[k],\\
        \mathbf{w}[k]&=-(\mathbf{e}[k]-\mathbf{e}[k-1]).
    \end{aligned}
    \label{eq:process_model}
\end{equation}
The vision-based estimate is modeled as a direct observation of the state:
\begin{equation}
    \mathbf{p}_v[k]=\mathbf{p}[k]+\mathbf{v}[k].
    \label{eq:measurement_model}
\end{equation}
The process and measurement noises are modeled as mutually independent zero-mean Gaussian sequences, $\mathbf{w}[k]\sim\mathcal{N}(\mathbf{0},\boldsymbol{\Sigma}_w)$ and $\mathbf{v}[k]\sim\mathcal{N}(\mathbf{0},\boldsymbol{\Sigma}_v)$, where $\boldsymbol{\Sigma}_w$ represents the uncertainty of the model-based displacement over one time step, with $\boldsymbol{\Sigma}_w=\mathrm{diag}(\sigma_{w,x}^2,\sigma_{w,y}^2,\sigma_{w,z}^2)$ and $\boldsymbol{\Sigma}_v=\mathrm{diag}(\sigma_{v,x}^2,\sigma_{v,y}^2,\sigma_{v,z}^2)$. It should be noted that the nonlinearities of the Bouc--Wen model and the forward kinematics are evaluated outside the filter and enter \eqref{eq:process_model} only through the known input $\mathbf{u}[k]$. Both \eqref{eq:process_model} and \eqref{eq:measurement_model} are therefore linear in the state with identity state-transition and observation matrices, so that the standard Kalman filter applies without linearization.

\subsubsection{Recursive Fusion}
Let $\mathbf{p}_f[k]$ and $\mathbf{P}_f[k]$ denote the fused position estimate and its error covariance at time step $k$, respectively, and let $\gamma[k]\in\{0,1\}$ indicate whether a valid vision-based observation $\mathbf{p}_v[k]$ is available at time step $k$. At every time step, the prediction step propagates the previous estimate using the model-based displacement:
\begin{equation}
    \begin{aligned}
        \mathbf{p}_f^{-}[k]&=\mathbf{p}_f[k-1]+\mathbf{u}[k],\\
        \mathbf{P}_f^{-}[k]&=\mathbf{P}_f[k-1]+\boldsymbol{\Sigma}_w.
    \end{aligned}
    \label{eq:kf_prediction}
\end{equation}
If $\gamma[k]=1$, the correction step incorporates the vision-based observation:
\begin{equation}
    \begin{aligned}
        \mathbf{G}[k]&=\mathbf{P}_f^{-}[k]\left(\mathbf{P}_f^{-}[k]+\boldsymbol{\Sigma}_v\right)^{-1},\\
        \mathbf{p}_f[k]&=\mathbf{p}_f^{-}[k]+\mathbf{G}[k]\left(\mathbf{p}_v[k]-\mathbf{p}_f^{-}[k]\right),\\
        \mathbf{P}_f[k]&=\left(\mathbf{I}-\mathbf{G}[k]\right)\mathbf{P}_f^{-}[k],
    \end{aligned}
    \label{eq:kf_correction}
\end{equation}
where $\mathbf{G}[k]$ denotes the Kalman gain. If $\gamma[k]=0$, the correction step is skipped and the predicted values are retained:
\begin{equation}
    \mathbf{p}_f[k]=\mathbf{p}_f^{-}[k],
    \qquad
    \mathbf{P}_f[k]=\mathbf{P}_f^{-}[k],
    \label{eq:kf_no_observation}
\end{equation}
so that the fused estimate is advanced by the model-based displacement alone until the next valid observation becomes available. The filter is initialized at the first time step with a valid vision-based observation, which is taken as $k=0$, i.e., $\mathbf{p}_f[0]=\mathbf{p}_v[0]$ and $\mathbf{P}_f[0]=\boldsymbol{\Sigma}_v$. Since $\boldsymbol{\Sigma}_w$, $\boldsymbol{\Sigma}_v$, and $\mathbf{P}_f[0]$ are diagonal, $\mathbf{P}_f[k]$ and $\mathbf{G}[k]$ remain diagonal for all $k$, and \eqref{eq:kf_prediction}--\eqref{eq:kf_no_observation} decouple into three independent scalar filters along the $x$, $y$, and $z$ axes of the camera coordinate system. 

\color{black} 
\section{Experimental Setup} \label{sec:experiment}
\subsection{Robotic Prototype and Experimental Platform} \label{sec:prototype_setup}

\begin{figure*}[t]
    \centering
    \includegraphics[width=1.0\textwidth]{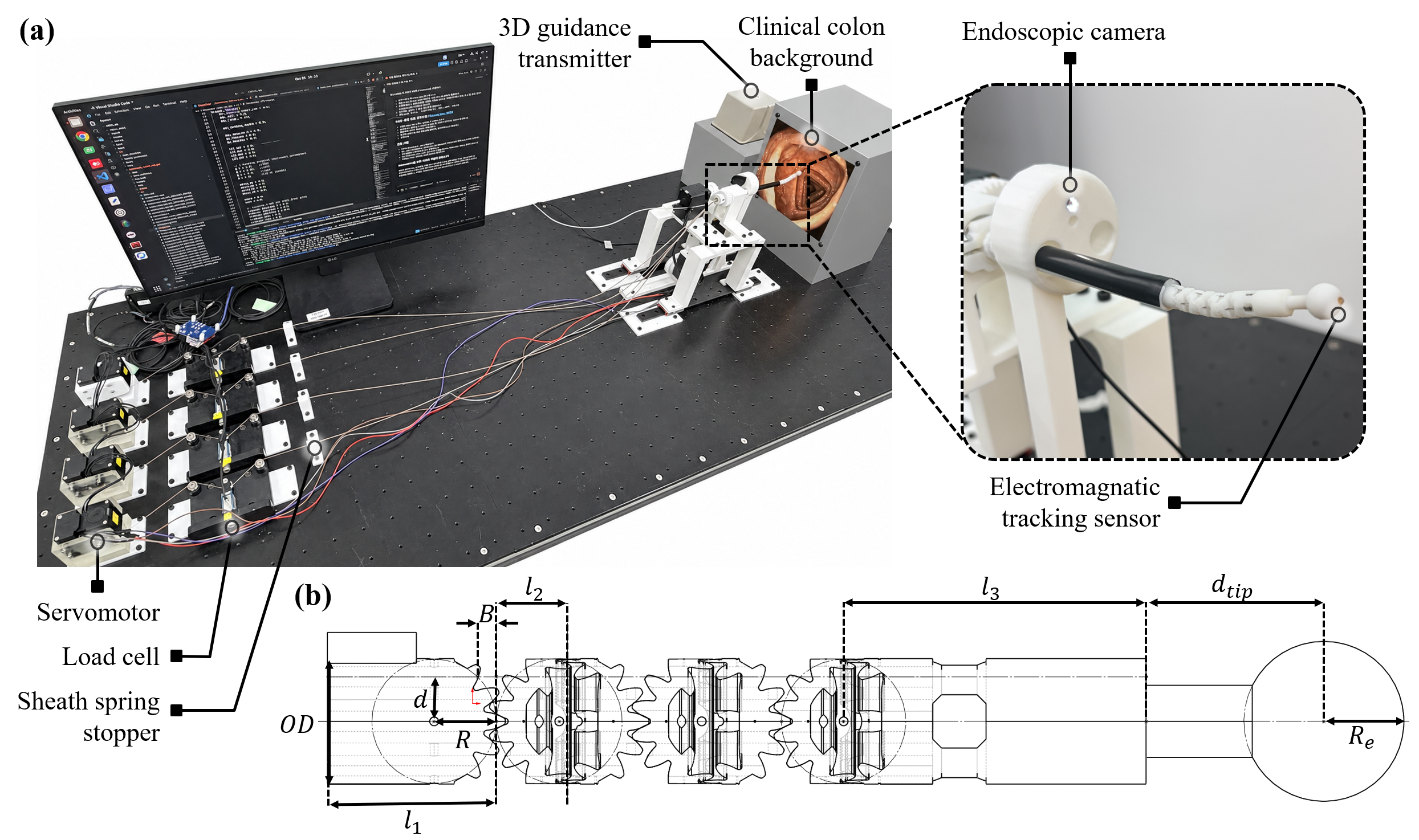}
    \caption{Overview of the experimental setup: (a) Testbed used for physical experiments to validate the proposed \textbf{MonoEndoPos} framework. Real colon images were used as the background of the experimental setup to simulate the visual appearance of the GI environment. The ground-truth 3D position of the ball-tip end-effector was measured using an electromagnetic tracking system (trakSTAR\texttrademark, Northern Digital Inc.). Tendon displacement was controlled using servomotors, while the initial tendon tension was regulated using load cells and a PID controller to ensure consistent initial conditions across all experiments; (b) Structural components of the developed four-DOF tendon-driven endoscopic robot. The robot consists of a base joint, a series of intermediate joints, a distal joint, and a ball-tip end-effector. Gear teeth were incorporated into the rolling surfaces to prevent relative slippage between adjacent joints during bending motions. The ball-shaped end-effector was adopted considering its clinical relevance and geometric simplicity for vision-based 3D position estimation.}
    \label{fig:5}
\end{figure*}

\begin{table}[t]
    \centering
    \caption{Geometric parameters of the developed endoscopic robot.}
    \label{tab:robot_parameters}
    \renewcommand{\arraystretch}{1.2}
    \begin{tabular}{clc}
        \hline
        \textbf{Parameter} & \textbf{Description} & \textbf{Value (mm)} \\
        \hline
        $R$           & Rolling surface radius    & 3.5 \\
        $B$           & Rolling joint parameter   & 1.05 \\
        $d$           & Rolling joint parameter   & 2.5 \\
        $l_1$         & Base joint length         & 9.5 \\
        $l_2$         & Intermediate joint length & 4 \\
        $l_3$         & Distal joint length       & 17.01 \\
        $d_{tip}$     & Tip offset distance       & 10 \\
        $\mathrm{OD}$ & Outer diameter            & 7 \\
        $R_e$         & Ball-tip radius           & 4.5 \\
        \hline
    \end{tabular}
\end{table}

Fig.~\ref{fig:5}(a) presents an overview of the experimental setup used to evaluate the proposed \textbf{MonoEndoPos} framework. We designed and fabricated a 4-DOF tendon-driven endoscopic robot equipped with a spherical end-effector (ball tip), selected for its clinical relevance and geometric simplicity, as discussed in Section~\ref{sec:vision_based_estimator}. The robot comprises a base joint, a series of intermediate joints, a distal joint, and a ball-tip end-effector. The overall length of the robot is determined by the number and dimensions of its constituent joints and the geometry of the end-effector. Rolling joints were adopted for the bending mechanism owing to their widespread use in tendon-driven endoscopic robots and mechanical simplicity. As illustrated in Fig.~\ref{fig:5}(b), intermeshing gear teeth were incorporated into the rolling surfaces to prevent slippage between adjacent joints during bending. The geometric parameters and design specifications of the fabricated robot are summarized in Table~\ref{tab:robot_parameters}. The base and distal joint radii $R_b$ and $R_d$ defined in Section~\ref{sec:metric-scale} are identical for the robot used in this study, such that $R_b = R_d = \frac{\mathrm{OD}}{2}$.

Most robot components requiring high dimensional accuracy were fabricated using a masked stereolithography (MSLA) 3D printer (Form 4, Formlabs Inc.), while the remaining components were manufactured using a fused deposition modeling (FDM) 3D printer (P2S, Bambu Lab). Stainless steel tendons with a \(7 \times 7\) wire construction and a diameter of 0.36~mm were used to actuate the robot. Tendon displacements were controlled using servomotors (DYNAMIXEL XM540-W270-R, ROBOTIS). To establish consistent initial conditions across all experiments, the tendon pretension was regulated \textcolor{black}{to 3~N} prior to each experiment using a proportional--integral--derivative (PID) controller with feedback from load cells (333FDX, KTOYO CO.). Robot control, data acquisition, and all computations associated with the proposed \textbf{MonoEndoPos} framework were performed on a single workstation equipped with an NVIDIA GeForce RTX 2080 Ti GPU.


An electromagnetic (EM) tracking system (trakSTAR\texttrademark, Northern Digital Inc.) was employed to obtain ground-truth measurements of the 3D end-effector position. As shown in Fig.~\ref{fig:5}(a), the EM sensor was rigidly mounted at the geometric center of the ball tip. To minimize magnetic field distortions induced by nearby metallic structures, the EM tracking system was positioned at a sufficient distance from the metallic base of the experimental setup. 


Prior to the experiments, a rigid-body transformation from the EM tracking coordinate frame to the camera coordinate frame was determined through a calibration procedure. This transformation was subsequently applied to the measured 3D positions to enable direct comparison with the estimated end-effector positions in the camera coordinate frame. The endoscopic images were acquired at 30~frames per second, and the EM measurements were acquired at 50~Hz. The endoscopic images, EM measurements, and motor data were recorded with timestamps and temporally synchronized to the image timestamps for evaluation.

\subsection{Experimental Scenarios} \label{sec:experimental_scenarios}
To quantitatively evaluate the position estimation accuracy of the proposed \textbf{MonoEndoPos} framework under different motion conditions, two experimental trajectories were designed, involving a combination of pitch bending and rotational motions and a circular motion in 3D space, respectively.

The first trajectory consisted of sequential pitch bending and bidirectional rotational motions. \textcolor{black}{The pitch angle was initially set to 90$^\circ$ and subsequently reduced to 60$^\circ$, 45$^\circ$, and 30$^\circ$.} At each pitch angle \textcolor{black}{(90$^\circ$, 60$^\circ$, 45$^\circ$, and 30$^\circ$)}, the rotation angle was increased from 0$^\circ$ to 90$^\circ$ and then returned to 0$^\circ$ while maintaining a constant pitch angle. Upon completion of each rotational cycle, the pitch angle was \textcolor{black}{changed to the next configuration}, and the same rotational motion was repeated until all four pitch configurations were evaluated. The second trajectory was designed to evaluate the position estimation accuracy during continuous circular motion in 3D space. Considering the overall length and kinematic constraints of the endoscopic robot, a circular trajectory with a radius of approximately 10~mm was generated. The robot end-effector was commanded to trace the circular trajectory in the clockwise direction for four consecutive revolutions.

Each experimental trajectory was repeated five times, resulting in a total of ten experimental trials. For each trial, four sets of 3D end-effector position data were obtained, comprising the ground-truth positions measured by the EM tracking system, the position estimates obtained solely from the vision-based estimator, those obtained solely from the model-based estimator, and the fused position estimates obtained from the proposed \textbf{MonoEndoPos} framework using a Kalman filter. All position data were expressed in the camera coordinate frame to ensure a consistent comparison. To quantitatively evaluate the position estimation accuracy of each approach, the root mean square error (RMSE) was adopted as the evaluation metric. The 3D position error at each sampling instant was defined as the Euclidean distance between the estimated end-effector position and the corresponding ground-truth position measured by the EM tracking system. For each experimental trial, the RMSE was calculated over all samples separately for the vision-based estimator, the model-based estimator, and the proposed \textbf{MonoEndoPos} framework.

\section{Results}\label{sec:results}

\begin{figure*}[t]
    \centering
    \includegraphics[width=1.0\textwidth]{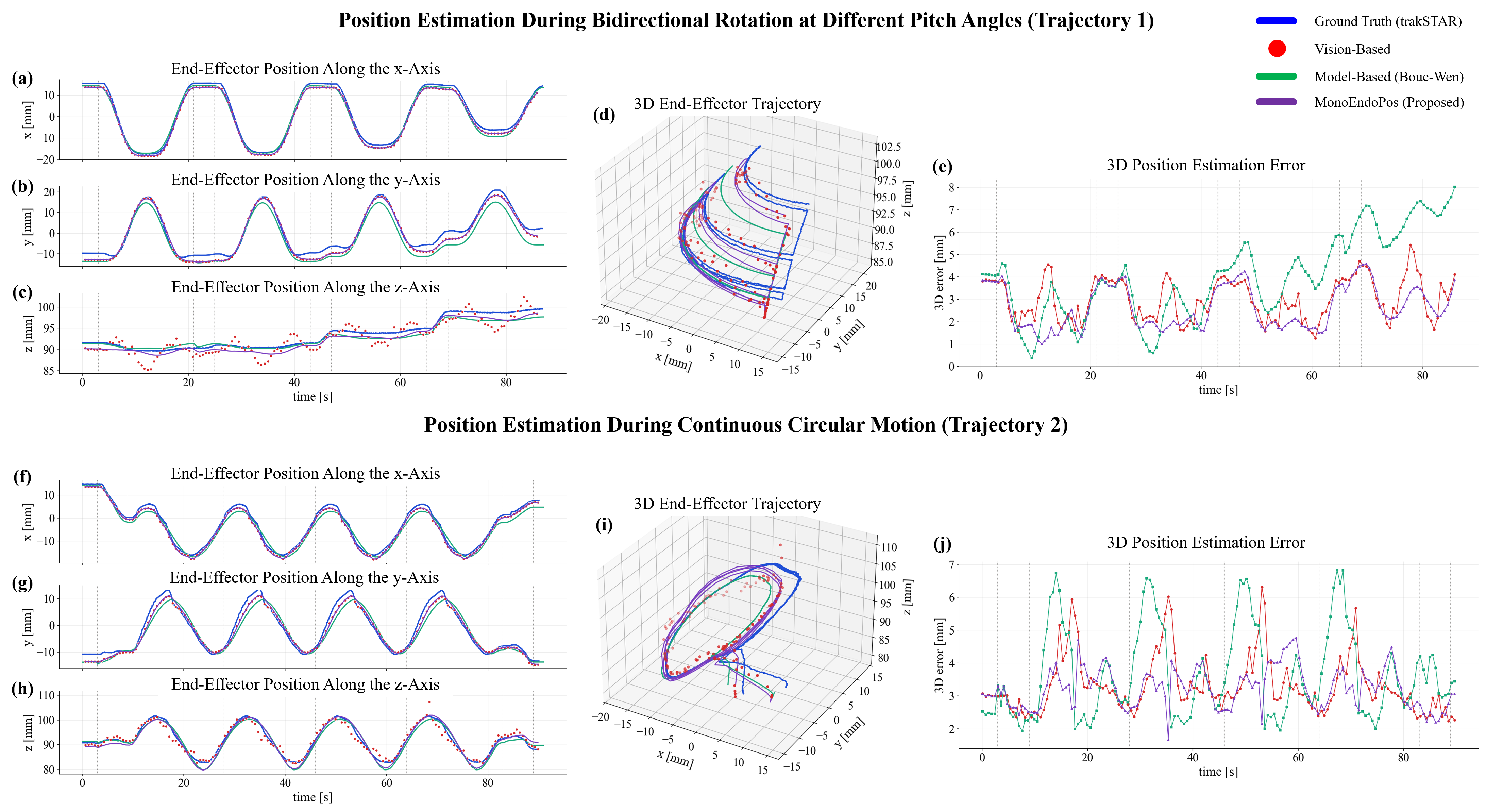}
    \caption{Representative experimental results of 3D end-effector position estimation obtained using the vision-based estimator, the model-based estimator, and the proposed \textbf{MonoEndoPos} framework for the two experimental trajectories. (a)--(e) Experimental results for Trajectory 1 involving bidirectional rotation at different pitch angles. (f)--(j) Experimental results for Trajectory 2 involving continuous circular motion. (a)--(c) and (f)--(h) Estimated and ground-truth end-effector positions along the $x$-, $y$-, and $z$-axes, respectively. (d) and (i) Comparison of the estimated and ground-truth 3D end-effector trajectories. (e) and (j) 3D Euclidean position errors relative to the ground truth measured by the EM tracking system (trakSTAR).}
    \label{fig:6}
\end{figure*}

Fig.~\ref{fig:6} presents a comparison of the 3D end-effector position estimation results obtained using the vision-based estimator, the model-based estimator, and the proposed \textbf{MonoEndoPos} framework for the two experimental trajectories. Fig.~\ref{fig:6}(a)--(e) and (f)--(j) correspond to Trajectories 1 and 2, respectively. Specifically, Fig.~\ref{fig:6}(a)--(c) and (f)--(h) illustrate the temporal variations in the estimated and ground-truth end-effector positions along the \(x\)-, \(y\)-, and \(z\)-axes, respectively, while Fig.~\ref{fig:6}(d) and (i) compare the corresponding 3D end-effector trajectories. In Fig.~\ref{fig:6}(a)--(d) and (f)--(i), the solid blue lines represent the ground-truth positions measured by the EM tracking system, the red dots indicate the vision-based position estimates, the solid green lines represent the model-based position estimates incorporating Bouc--Wen hysteresis modeling, and the solid purple lines represent the position estimates obtained using the proposed \textbf{MonoEndoPos} framework. Fig.~\ref{fig:6}(e) and (j) present the time histories of the 3D Euclidean position errors relative to the ground truth, where the red, green, and purple lines correspond to the vision-based estimator, the model-based estimator, and the proposed \textbf{MonoEndoPos} framework, respectively.

Across the five repeated trials for each trajectory, the proposed \textbf{MonoEndoPos} framework achieved the lowest mean 3D RMSE among the three estimation approaches. For Trajectory 1, the vision-based and model-based estimators yielded mean 3D RMSEs of 2.94~mm and 3.90~mm, respectively, whereas \textbf{MonoEndoPos} achieved a mean 3D RMSE of 2.59~mm, corresponding to reductions of approximately 11.9\% and 33.6\%, respectively. Similarly, for Trajectory 2, the vision-based and model-based estimators exhibited mean 3D RMSEs of 3.22~mm and 3.94~mm, respectively. The proposed framework reduced the mean 3D RMSE to 2.93~mm, representing reductions of approximately 9.0\% and 25.6\%, respectively. These results demonstrate that integrating vision-based observations with hysteresis-aware kinematic predictions consistently improved the overall 3D position estimation accuracy across both experimental trajectories. Detailed quantitative results, including the axis-wise and 3D RMSEs for each estimation approach, are summarized in Table~\ref{tab:position_estimation_results}.

\section{Discussion}\label{sec:discussion}
\begin{table*}[t]
    \centering
    \caption{Comparison of End-Effector Position Estimation Accuracy
    Across Five Repeated Trials for Each Experimental Trajectory}
    \label{tab:position_estimation_results}
    \renewcommand{\arraystretch}{1.3}
    \setlength{\tabcolsep}{10pt}
    \begin{tabular}{clcccc}
        \hline
        \hline
        \textbf{Trajectory} &
        \textbf{Estimation Method} &
        \textbf{$x$ RMSE [mm]} &
        \textbf{$y$ RMSE [mm]} &
        \textbf{$z$ RMSE [mm]} &
        \textbf{3D RMSE [mm]} \\
        \hline
        \multirow{3}{*}{Trajectory 1}
        & Vision-Based
        & $1.19 \pm 0.40$
        & $2.06 \pm 0.34$
        & $1.64 \pm 0.14$
        & $2.94 \pm 0.15$ \\

        & Model-Based (Bouc--Wen)
        & $1.34 \pm 0.18$
        & $3.52 \pm 0.34$
        & $0.99 \pm 0.04$
        & $3.90 \pm 0.31$ \\

        & \textbf{MonoEndoPos (Proposed)}
        & $1.20 \pm 0.38$
        & $2.07 \pm 0.34$
        & $0.84 \pm 0.24$
        & $2.59 \pm 0.28$ \\
        \hline
        \multirow{3}{*}{Trajectory 2}
        & Vision-Based
        & $1.94 \pm 0.68$
        & $1.47 \pm 0.10$
        & $2.00 \pm 0.25$
        & $3.22 \pm 0.35$ \\

        & Model-Based (Bouc--Wen)
        & $2.19 \pm 0.20$
        & $2.82 \pm 0.09$
        & $1.64 \pm 0.14$
        & $3.94 \pm 0.13$ \\

        & \textbf{MonoEndoPos (Proposed)}
        & $1.91 \pm 0.69$
        & $1.63 \pm 0.11$
        & $1.40 \pm 0.09$
        & $2.93 \pm 0.40$ \\
        \hline
        \hline
    \end{tabular}

    \vspace{1mm}
    \begin{minipage}{0.98\textwidth}
        \footnotesize
        Values are reported as the mean $\pm$ standard deviation
        across five repeated trials.
    \end{minipage}
\end{table*}

This study presented \textbf{MonoEndoPos}, a monocular framework for metric-scale 3D end-effector position estimation in tendon-driven endoscopic robots that integrates metrically calibrated visual observations with hysteresis-aware kinematic predictions. A key contribution of this study is the exploitation of the known geometry of the endoscopic robot itself as a metric reference to compensate for scale inaccuracies in monocular depth estimation, eliminating the need for stereo-based initialization or additional sensing hardware for metric-scale calibration. Furthermore, by leveraging the zero-shot capabilities of pretrained foundation models, the proposed framework reduces reliance on robot-specific training data and facilitates adaptation to different endoscopic robot designs without retraining the foundation models. Another distinguishing feature of \textbf{MonoEndoPos} is the integration of visual observations and hysteresis-aware kinematic predictions through a Kalman filter, which exploits their complementary characteristics to mitigate the effects of uncertainties in monocular depth estimation and inaccuracies in hysteresis modeling. Collectively, these features provide a practical approach to improving metric-scale 3D position estimation accuracy while maintaining a simple sensing configuration.

Although this study focused on metric-scale 3D end-effector position estimation, the proposed framework could serve as a foundation for advancing the autonomy of robotic endoscopic surgery. As discussed in the Introduction, the limited space and structural constraints of endoscopic robots make it challenging to integrate electrical sensors, such as encoders, directly into their joints. Consequently, accurate estimation of the end-effector state remains challenging, particularly in the presence of nonlinear transmission characteristics and hysteresis associated with tendon-driven actuation. Compared with conventional rigid-link robots equipped with joint-level sensing, these limitations have hindered the implementation of reliable closed-loop control and remain a major obstacle to advancing endoscopic robotic systems beyond teleoperation. In this regard, the proposed \textbf{MonoEndoPos} framework offers a potential means of providing metric-scale position feedback without requiring additional sensing hardware within the robot. However, further investigation is required to determine whether the estimation accuracy, temporal stability, and computational latency of the proposed framework are sufficient to support reliable closed-loop position control. Establishing such capabilities would represent an important step toward the realization of autonomous robotic endoscopic surgery.

As illustrated in Fig.~\ref{fig:6} and summarized in Table~\ref{tab:position_estimation_results}, the experimental results demonstrate the feasibility of metric-scale 3D end-effector position estimation using a single monocular endoscopic camera without requiring additional cameras or sensing hardware for position estimation. Despite the improvements achieved through the integration of vision-based observations and model-based predictions, the proposed \textbf{MonoEndoPos} framework exhibited mean 3D RMSEs of 2.59~mm and 2.93~mm for Trajectories 1 and 2, respectively, with an overall average of 2.76~mm. Although these results are promising, the current level of estimation accuracy may still be insufficient for autonomous execution of delicate surgical tasks requiring precise manipulation within the GI tract. Further improvements in the accuracy of both the vision-based and model-based estimators are therefore necessary to advance the proposed framework toward autonomous robotic endoscopic surgery. Regarding vision-based position estimation, Fig.~\ref{fig:6}(c) and (h) reveal noticeable fluctuations in the estimated end-effector positions along the \(z\)-axis, corresponding to the depth direction of the endoscopic camera. Although UniDepthV2 is a high-performance foundation model capable of monocular metric depth estimation, its frame-by-frame inference does not explicitly enforce temporal consistency across consecutive images. Consequently, even small variations in the input images may introduce fluctuations in the estimated depth, resulting in inconsistencies in the reconstructed 3D end-effector positions over time. While the proposed geometry-based metric-scale calibration compensates for scale inaccuracies in monocular depth estimation, frame-to-frame depth variations may persist after calibration. Future research could investigate the incorporation of more advanced depth estimation foundation models that explicitly account for temporal consistency across consecutive video frames to improve the accuracy and stability of vision-based position estimation. Regarding model-based position estimation, a common approach to characterizing the hysteretic behavior of tendon-driven endoscopic robots is to independently model the hysteresis of each bending DOF and subsequently estimate the end-effector position through forward kinematics. However, this indirect approach introduces potential sources of error, as inaccuracies in the estimated bending angles propagate through the forward kinematic model and ultimately affect the estimated 3D end-effector position. Furthermore, independent hysteresis modeling of individual bending DOFs may not fully capture the coupled nonlinear behavior of the tendon-driven mechanism. These limitations may partially explain the relatively large position estimation errors observed in Fig.~\ref{fig:6}(e) and (j), particularly for the model-based estimator. Accordingly, future research will investigate a direct hysteresis modeling approach that exploits the metrically calibrated 3D end-effector positions obtained through the proposed vision-based calibration method to characterize the hysteretic relationship between tendon displacements and Cartesian end-effector positions. Such an approach could reduce the propagation of bending angle estimation errors through forward kinematics and improve the accuracy of model-based position estimation.

Finally, the experimental evaluation in this study was conducted in a dry-lab environment using a 3D-printed endoscopic robot prototype to assess the engineering feasibility of the proposed framework. However, translating the proposed approach into clinical practice presents additional challenges. \textcolor{black}{Whereas the prototype used in this study has an outer diameter of 7~mm,}  Endoscopic robotic instruments intended for clinical applications may require further miniaturization to an outer diameter of approximately 3~mm \cite{hwang2020k, kim2023endoscopic}, potentially reducing the number of image pixels available for joint segmentation and geometric scale calibration. 
Furthermore, during actual endoscopic procedures, such as endoscopic submucosal dissection (ESD), various factors, including blood splatter, surgical smoke generated during tissue dissection, and partial occlusion by surrounding tissues, may substantially degrade the quality of endoscopic images. Such conditions could compromise the accuracy and reliability of both monocular depth estimation and robot segmentation, ultimately affecting the performance of the proposed framework. Therefore, future studies should investigate the robustness of \textbf{MonoEndoPos} using miniaturized endoscopic robots under clinically representative conditions, including \textit{ex vivo} and \textit{in vivo} experiments. Demonstrating reliable end-effector position estimation under these challenging conditions will be essential for establishing the clinical relevance of the proposed framework and advancing its application toward autonomous robotic endoscopic surgery.
\section{Concluding Remarks}\label{sec:conclusion}

This study presented \textbf{MonoEndoPos}, a monocular framework for metric-scale 3D end-effector position estimation in tendon-driven endoscopic robots. The proposed framework exploits the known robot geometry for metric-scale calibration and integrates visual observations with hysteresis-aware kinematic predictions through a Kalman filter without requiring additional sensing hardware or robot-specific retraining of the foundation models. Experimental results demonstrated improved estimation accuracy over both standalone estimators, achieving an average 3D RMSE of 2.76~mm across the two experimental trajectories.

Future research will focus on improving estimation accuracy and temporal stability by incorporating depth estimation models with enhanced temporal consistency and developing a direct Cartesian-space hysteresis modeling approach using metrically calibrated visual observations. Further investigations will also assess the suitability of the proposed framework for closed-loop position control, particularly in terms of estimation accuracy, reliability, and computational latency. In addition, experimental validation using miniaturized endoscopic robots under clinically representative conditions, including \textit{ex vivo} and \textit{in vivo} experiments, will be conducted to evaluate its robustness against visual disturbances encountered during endoscopic procedures. These efforts will contribute to establishing a reliable position feedback mechanism for advancing the autonomy of robotic endoscopic surgery.
\bibliographystyle{IEEEtran}
\bibliography{bibliography}



\raggedbottom

\makeatletter
\def\@IEEEBIOskipN{2\baselineskip}
\makeatother

\begin{IEEEbiography}[{\includegraphics[width=1in,height=1.25in,clip,keepaspectratio]{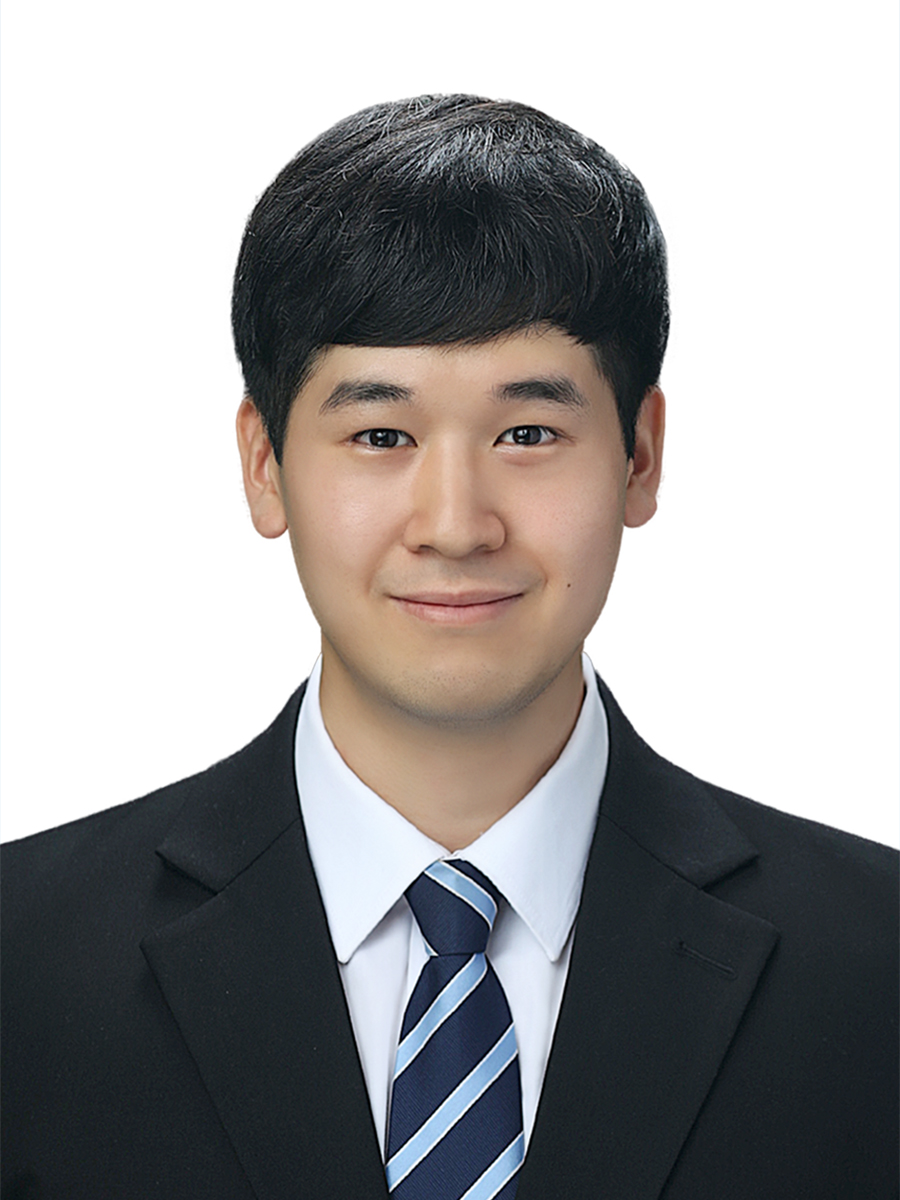}}]{Dong-Geol Lee} received the B.S. degree from the Division of Robotics, Kwangwoon University, Seoul, Republic of Korea, in 2019, and the M.S. degree from the Robotics Program, Korea Advanced Institute of Science and Technology (KAIST), Daejeon, Republic of Korea, in 2021. He is currently pursuing the Ph.D. degree with the Robotics Program, KAIST, Daejeon, Republic of Korea. His research interests primarily focus on telerobotics, robot/AI-assisted surgery, and task automation and learning.
\end{IEEEbiography}

\begin{IEEEbiography}[{\includegraphics[width=1in,height=1.25in,clip,keepaspectratio]{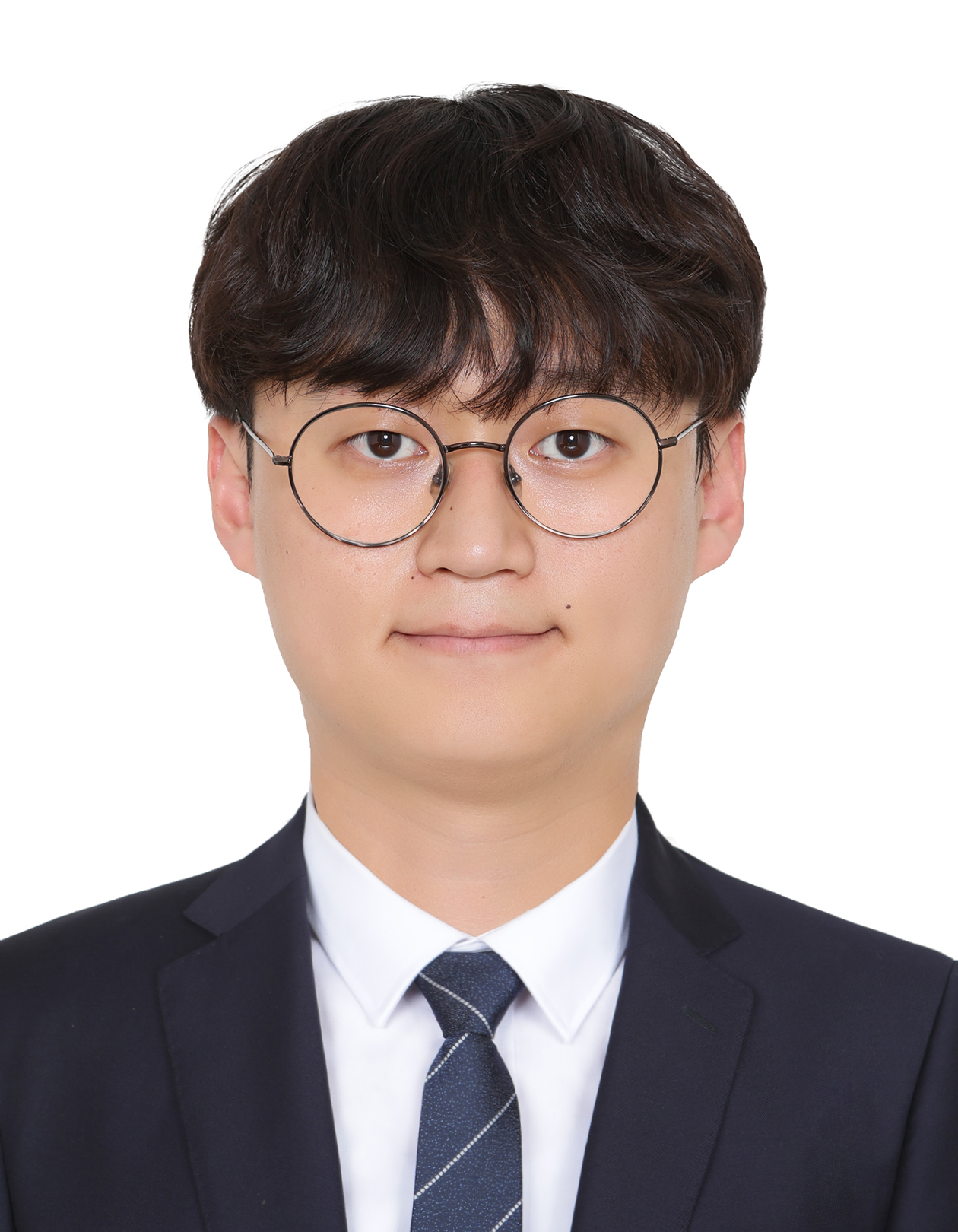}}]{HAE YEON PARK} 
received the B.S. degree in electrical engineering from Kookmin University, Seoul, Republic of Korea, in 2019, and the M.S. and Ph.D. degrees in electrical engineering from Pohang University of Science and Technology (POSTECH), Pohang, Republic of Korea, in 2021 and 2025, respectively. From 2025 to 2026, he was a Staff Engineer with the Device Solutions Division, Samsung Electronics. He is currently an Assistant Professor with the Department of Electronic Engineering, Pukyong National University, Busan, Republic of Korea. His research interests include control theory, time-delay networked control systems, and their applications to robotic systems.
\end{IEEEbiography}

\begin{IEEEbiography}[{\includegraphics[width=1in,height=1.25in,clip,keepaspectratio]{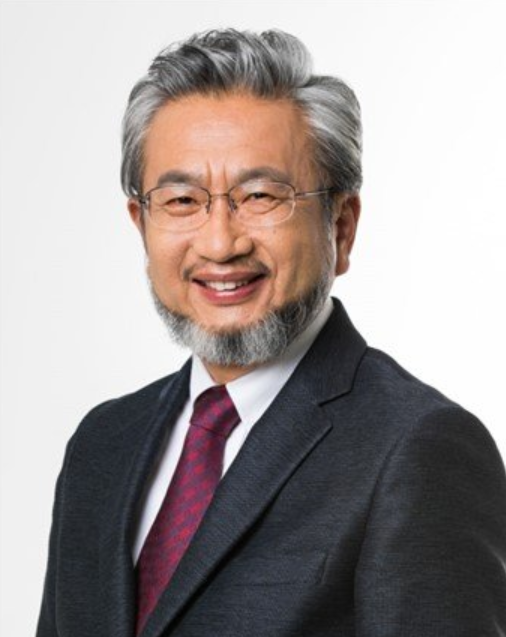}}]{Dong-Soo Kwon} received the B.S. degree in mechanical engineering from Seoul National University, Seoul, Republic of Korea, in 1980, the M.S. degree in mechanical engineering from Korea Advanced Institute of Science and Technology (KAIST), Daejeon, Republic of Korea, in 1982, and the Ph.D. degree in mechanical engineering from the Georgia Institute of Technology, Atlanta, GA, USA, in 1991. From 1991 to 1995, he was a Research Staff Member at Oak Ridge National Laboratory, Oak Ridge, TN, USA. He joined the Department of Mechanical Engineering, KAIST, in 1995, where he served as Professor and is currently an Emeritus Professor. He is also the CEO of ROEN Surgical. His research interests include medical robotics, haptic interfaces, telerobotics, human–robot interaction, surgical robotic systems, and parallel manipulators. He is a member of IEEE, KSME, and ICASE.
\end{IEEEbiography}

\begin{IEEEbiography}[{\includegraphics[width=1in,height=1.25in,clip,keepaspectratio]{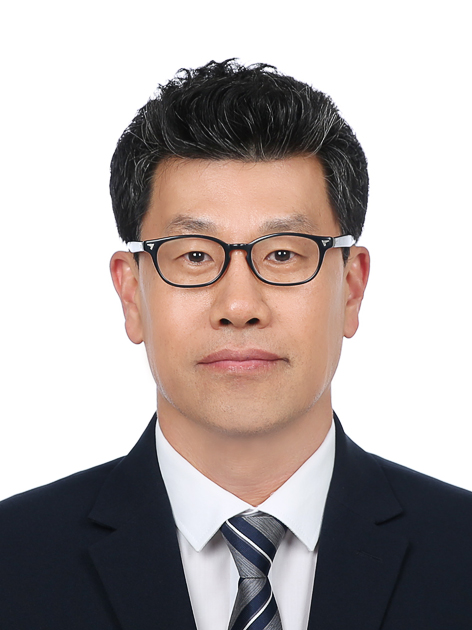}}]{Jee-Hwan Ryu} (Fellow, IEEE) received the B.S. degree in mechanical engineering from Inha University, Incheon, South Korea, in 1995, and the M.S. and Ph.D. degrees in the Department of Mechanical Engineering from Korea Advanced Institute of Science and Technology (KAIST), Daejeon, South Korea, in 1997 and 2002, respectively. He is currently a Professor with the Department of Civil and Environmental Engineering, KAIST. His research interests include haptics, telerobotics, soft robots, exoskeletons, and autonomous vehicles.
\end{IEEEbiography}

\begin{IEEEbiography}[{\includegraphics[width=1in,height=1.25in,trim=1cm 0.5cm 1cm 0.5cm,clip]{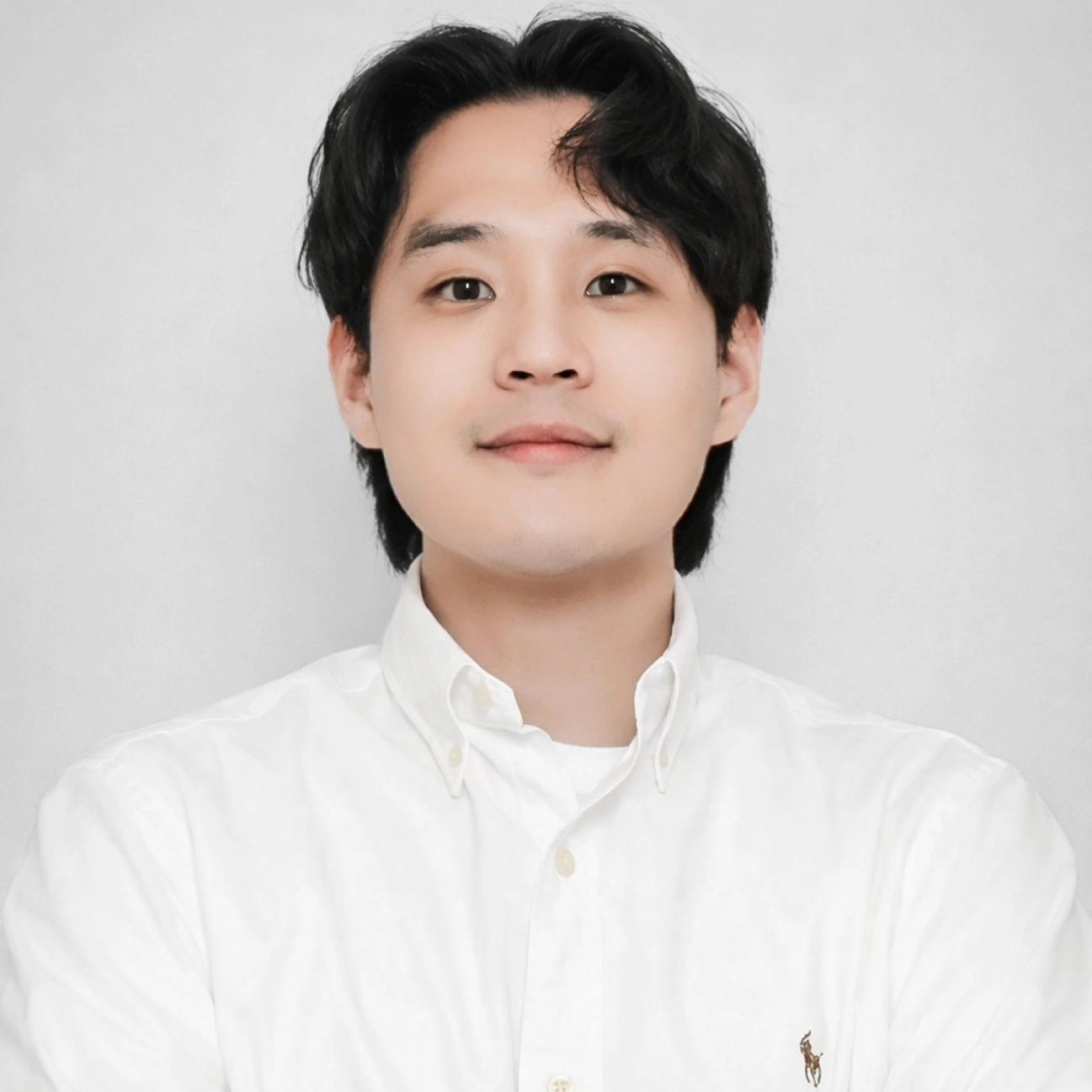}}]{Hansoul Kim} received the B.S. degree from the School of Robotics, Kwangwoon University, Seoul, Republic of Korea, in 2017, the M.S. degree from the Robotics Program, Korea Advanced Institute of Science and Technology (KAIST), Daejeon, Republic of Korea, in 2019, and the Ph.D. degree from the Department of Mechanical Engineering, KAIST, in 2022. From 2022 to 2023, he was a Postdoctoral Researcher with the Walker Department of Mechanical Engineering and Texas Robotics, The University of Texas at Austin, Austin, TX, USA. From 2023 to 2024, he was a Postdoctoral Researcher with the Department of Electrical Engineering and Computer Sciences, University of California, Berkeley, Berkeley, CA, USA. From 2024 to 2026, he was an Assistant Professor with the Division of Mechanical Systems Engineering, Myongji University, Yongin, Republic of Korea. He is currently an Assistant Professor with the School of Robotics, Kwangwoon University, Seoul, Republic of Korea. His research interests include surgical robotics, AI-assisted robotic surgery, robot task automation, soft robotics, and mechanism design.
\end{IEEEbiography}

\vfill


\end{document}